# TotalChest: An Automatic 71-Structure Segmentation Model for Chest CT with Application to Anatomical Network Analysis

Hanzhe Li[†a], Lin Fu[†b], Xinyi Chen[†b], Xin-Gui Peng[*b] and Ziwei Nie[a,*]

[a] *School of Mathematics, Nanjing University, 22 Hankou Road, Nanjing, 210093, China*
[b] *Department of Radiology, Zhongda Hospital, School of Medicine, Southeast University, 87 Dingjiaqiao, Nanjing, 210009, China*

## ABSTRACT

Background and Objective: Robust automated chest CT segmentation can support multistructure measurement in large cohorts. We developed TotalChest for 71-structure segmentation and evaluated applications to anatomical association networks and intercostal muscle quantification.

**Methods:** TotalChest was developed using a three-stage nnU-Net training strategy combining 192 expert-refined scans, pseudo-label pre-training on 4,546 scans, and fine-tuning. In a 3,967-scan cohort, group-level anatomical networks were constructed from age- and sex-adjusted CT attenuation measurements. Network density, clustering coefficient, modularity, node degree, and pairwise correlations were compared between disease groups and healthy controls. Intercostal muscle volume was normalized to body surface area and compared across groups. TotalChest is publicly available at https://doi.org/10.5281/zenodo.24105872.

**Results:** TotalChest achieved mean Dice $0.901 \pm 0.092$ across evaluable structures in the 71-label set on the combined internal test. For 60 shared structures in 30 pathological scans, Dice was 0.898 versus 0.828 for TotalSegmentator and 0.845 for CADS. Public-dataset Dice was 0.916 for TotalChest and 0.939 for TotalSegmentator; COVID-19 lung Dice was 0.981, 0.944, and 0.960 for TotalChest, TotalSegmentator, and CADS. Disease-group networks had higher numerical density and modularity under the primary threshold, but density ordering reversed under significance-only selection. ICVI was lower in all disease groups ($P < 0.001$).

**Conclusions:** TotalChest demonstrated robust multi-structure segmentation across normal and pathological chest CT scans. Application to 3,967 scans revealed disease-associated differences in anatomical attenuation networks and lower intercostal muscle volume indices across all four disease groups relative to healthy controls, supporting automated, large-scale quantitative analysis of thoracic anatomy.

## 1. Introduction

Chest CT depicts pulmonary abnormalities together with cardiovascular, skeletal, visceral, and chest-wall structures. Automated segmentation provides a basis for extracting their volumes and attenuation measurements for quantitative imaging research [1]. In pneumonia-related critical illness, including sepsis and acute respiratory distress syndrome (ARDS), a multistructure approach may complement assessment of lung abnormalities [2, 3]. Its usefulness depends on both segmentation accuracy and appropriately defined downstream analyses.

The nnU-Net framework supports configurable biomedical image segmentation [4]. TotalSegmentator and CADS extend automated CT segmentation to broad anatomical label sets [5, 6], while VIBESegmentator includes torso and body-composition structures in MRI and CT [7]. These advances make broad claims of unique anatomical coverage difficult to sustain. For a thoracic application, the relevant question is whether a specified label set, including intercostal muscles, can be measured consistently in the intended scans. Respiratory muscle segmentation provides a rationale for including chest-wall tissues [8], but successful delineation alone does not establish a clinical functional measure.

[*] Corresponding authors. Xin-Gui Peng: xin-guipeng@seu.edu.cn; Ziwei Nie: nieziwei@nju.edu.cn
† Li,Fu and Chen contribute equally to this work.

Obtaining expert annotations for many structures is labor-intensive. Combining model-generated labels with manual refinement and pseudo-label training offers a practical development strategy. However, pseudo-label errors, small structures, and pathological appearances can affect performance. Evaluation should therefore distinguish training-stage comparisons, shared-label comparisons with other tools, and structure-specific results rather than rely on a single overall Dice value.

We developed TotalChest using 192 expert-refined scans and 4,546 unlabeled scans in a three-stage training strategy. The model segments 71 structures, including intercostal muscles, subcutaneous fat, and pectoralis major. We evaluated segmentation accuracy and robustness across normal and pathological chest CT scans using internal and public datasets. We then applied TotalChest to a three-center cohort of 3,967 adults. The first application compares group-level attenuation association networks, drawing on graph-based approaches in imaging and critical illness [9, 10]. The second compares intercostal muscle volume indexed to body surface area. These applications demonstrate its utility for large-scale quantitative chest CT analysis.

# 2. Methods

## 2.1. Study design and datasets

This retrospective multicenter study was approved by the Institutional Review Board of Zhongda Hospital, Southeast University (2024ZDSYLL060-P01), with waiver of written informed consent. Reporting followed STROBE principles [11]. Dataset roles are summarized in Supplementary Methods S5 and Table S7.

### *2.1.1. Model development and evaluation data*

The expert-refined development dataset comprised 192 chest CT scans from Zhongda Hospital, collected between November 2016 and December 2017. Of 244 scans screened, 11 had incomplete thoracic coverage and 41 had severe motion or metal artifacts. Included appearances comprised pneumonia, pleural effusion, and thoracic deformity. An unlabeled dataset contained 4,546 routine health-check scans from January 2018 to June 2020; 87 scans with missing slices and 42 with severe artifacts were excluded from 4,675 screened scans.

The combined internal test comprised 30 pathological and 30 normal scans, all independent of training. A random subset of 200 scans from the public TotalSegmentator dataset provided an additional benchmark. A separate public COVID-19 dataset contained 20 scans independent of training and was used for lung evaluation.

### *2.1.2. Application cohort*

Adults undergoing noncontrast chest CT at Zhongda Hospital, the First People's Hospital of Lianyungang, and Northern Jiangsu People's Hospital between November 2016 and November 2021 were screened. Of 5,486 examinations, exclusions were age below 18 years ($n = 338$), incomplete thoracic or intercostal muscle coverage ($n = 711$), severe motion or metal artifacts ($n = 183$), and missing essential diagnostic information ($n = 287$). Figure 1 shows selection.

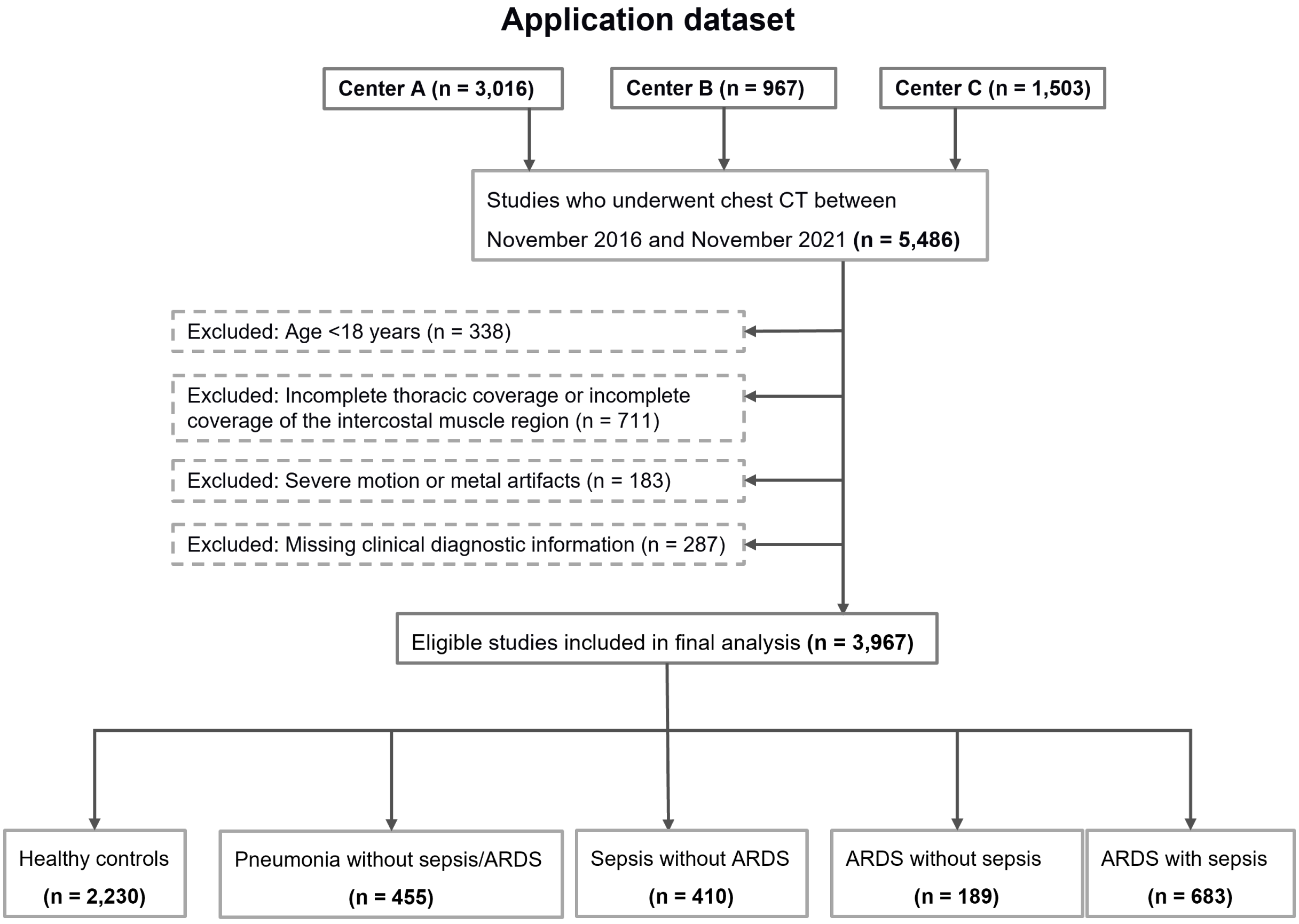

**Figure 1:** Application-cohort selection. Of 5,486 screened examinations, 3,967 adults were included: 2,230 controls, 455 pneumonia, 410 sepsis, 189 ARDS, and 683 ARDS with sepsis. Development and segmentation evaluation datasets are listed separately in Table S7.

The cohort contained healthy controls ($n = 2,230$), pneumonia without sepsis or ARDS ($n = 455$), sepsis without ARDS ($n = 410$), ARDS without sepsis ($n = 189$), and ARDS with sepsis ($n = 683$). Pneumonia was the primary infection source in all disease groups. Sepsis and ARDS followed Sepsis-3 and Berlin definitions [2, 12]. Healthy screening excluded known major cardiopulmonary disease, chronic kidney disease, and malignancy. Both applications used all 3,967 included scans.

## 2.2. CT acquisition

Noncontrast CT used routine protocols on multiple scanners, including GE Discovery CT750, Optima CT670, Optima CT680 and Revolution CT, Siemens SOMATOM Sensation 64 and Emotion 16, and iCT 256. Tube voltage was 120 kVp, current used automatic exposure control, pitch was 0.984–1.375, and reconstructed thickness was 1.25–5.0 mm. Images used soft-tissue reconstruction kernels and were stored in DICOM format.

## 2.3. TotalChest development

### *2.3.1. Annotation and architecture*

Seven specialized nnU-Net models and TotalSegmentator generated initial masks for the 192 development scans. Specialized models covered intercostal muscles, lungs, cardiac substructures, subcutaneous fat, pectoralis major, pulmonary airway, and pulmonary artery. Overlapping labels were resolved using a priority ranking based on validation performance; two experts manually refined the fused labels. lungs were annotated as a single label because pulmonary lesions often extend across bronchopulmonary segment boundaries, making whole-lung representation appropriate for organ-level assessment. Moreover, delineating individual segments in severely diseased lungs is susceptible to substantial interobserver variability. Annotation details are provided in Supplementary Methods S1.

TotalChest used the nnU-Net 2.0 three-dimensional full-resolution architecture with equally weighted Dice and cross-entropy loss. Input were resampled to 1.5-mm isotropic resolution, clipped to $[-1024, 1024]$, and Z-score normalized. Z-score normalization was used only for segmentation, while attenuation measurements were obtained on the HU scale. Detailed training configurations are provided in Supplementary Methods S1.

### *2.3.2. Three-stage training*

Stage 1 trained a baseline model on the expert-refined dataset using five-fold cross-validation, up to 1,000 epochs per fold, with initial learning rate 0.01 and validation-based early stopping. The fold ensemble generated predictions for the unlabeled dataset. Stage 2 assigned the class with the highest softmax probability and retained high-confidence pseudo-labels using a threshold of 0.7; lower-confidence voxels were excluded from pseudo-label supervision. A second model was trained from scratch on these 4,546 scans. Stage 3 fine-tuned this model on the expert-refined data with initial learning rate 0.001, frozen encoder, and updated decoder, for up to 500 epochs. Figure 2 shows the workflow; Figure 3 illustrates label coverage. Fine-tuning stopped after 50 epochs without improved validation Dice. The existing confidence-threshold comparison evaluated 0.5, 0.6, 0.7, 0.8, and 0.9; its outcome is reported separately from the final stage comparison. Stage and threshold comparisons are in Table S2 and Supplementary Methods S1.

## 2.4. Segmentation evaluation

Segmentation was assessed using Dice coefficients and the 95th-percentile Hausdorff distance (HD95, mm). Metrics were averaged across evaluable structures within each scan and then summarized across scans as mean ś between-scan SD, with equal scan weights. Structure-specific results are reported in Table S1.

Training-stage evaluation covered all 71 labels on the combined internal test set. Comparisons with TotalSegmentator and CADS used 60 shared thoracic structures on the internal and public TotalSegmentator datasets, and lung masks on the COVID-19 dataset. Paired comparisons used Wilcoxon signed-rank tests with FDR correction.

## 2.5. Quantitative applications and statistical analysis

Analyses used Python 3.11 and two-sided tests. For network comparisons, the Benjamini–Hochberg procedure controlled the false discovery rate (FDR) within specified comparison families [13].

### *2.5.1. Attenuation extraction and network construction*

Mean CT attenuation in Hounsfield units (HU) was extracted within each structure’s segmentation mask. The lungs were treated as a whole-organ label. For each structure, a linear model with age and sex was fitted in healthy controls and applied to all groups.

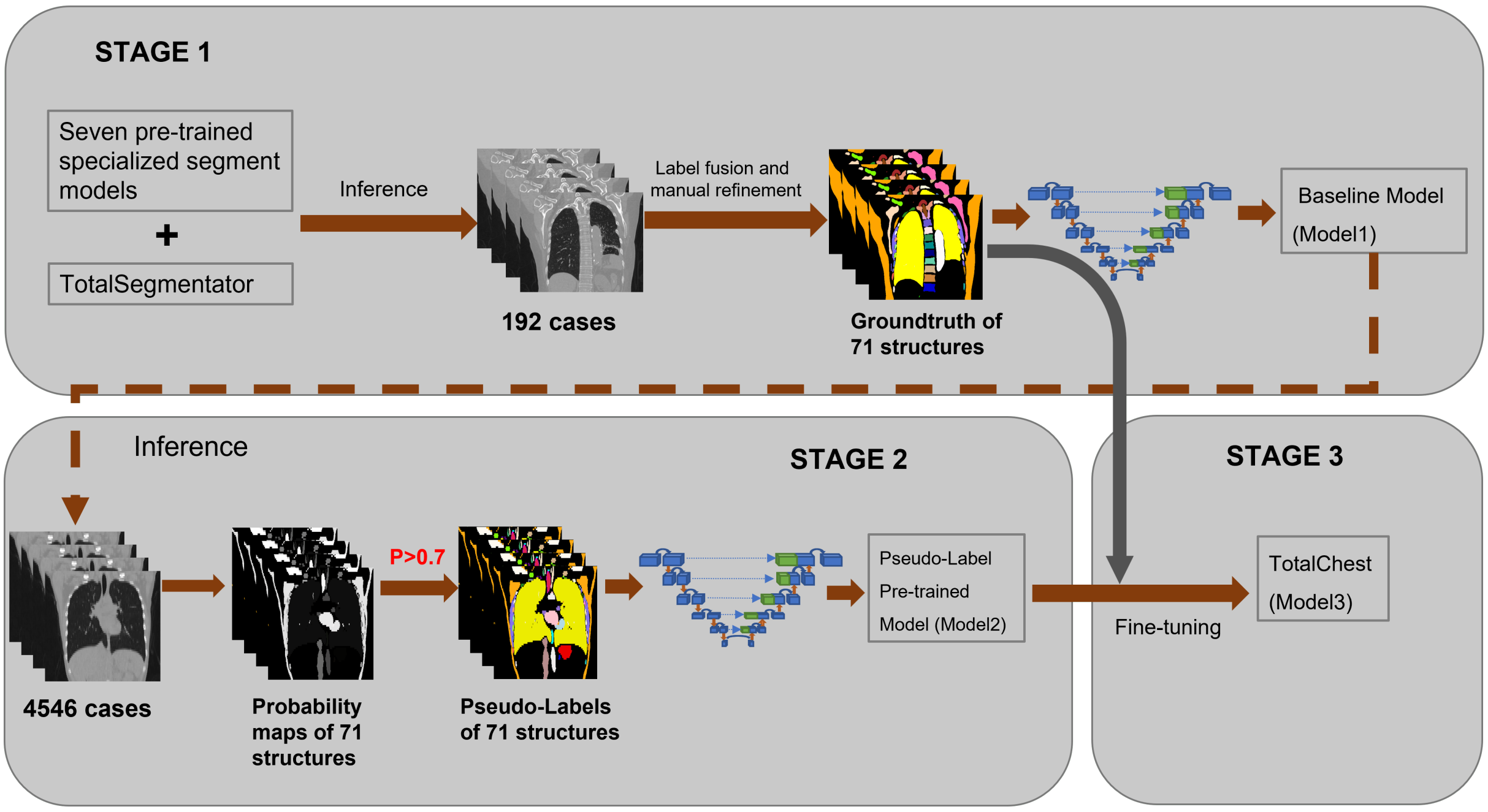

**Figure 2:** Three-stage TotalChest development. Initial labels from seven specialized models and TotalSegmentator were fused and manually refined on 192 scans. The baseline model generated pseudo-labels for 4,546 scans, followed by pre-training and fine-tuning. The notation $P > 0.7$ in the supplied diagram denotes prediction confidence. The 60 internal test scans were independent of training.

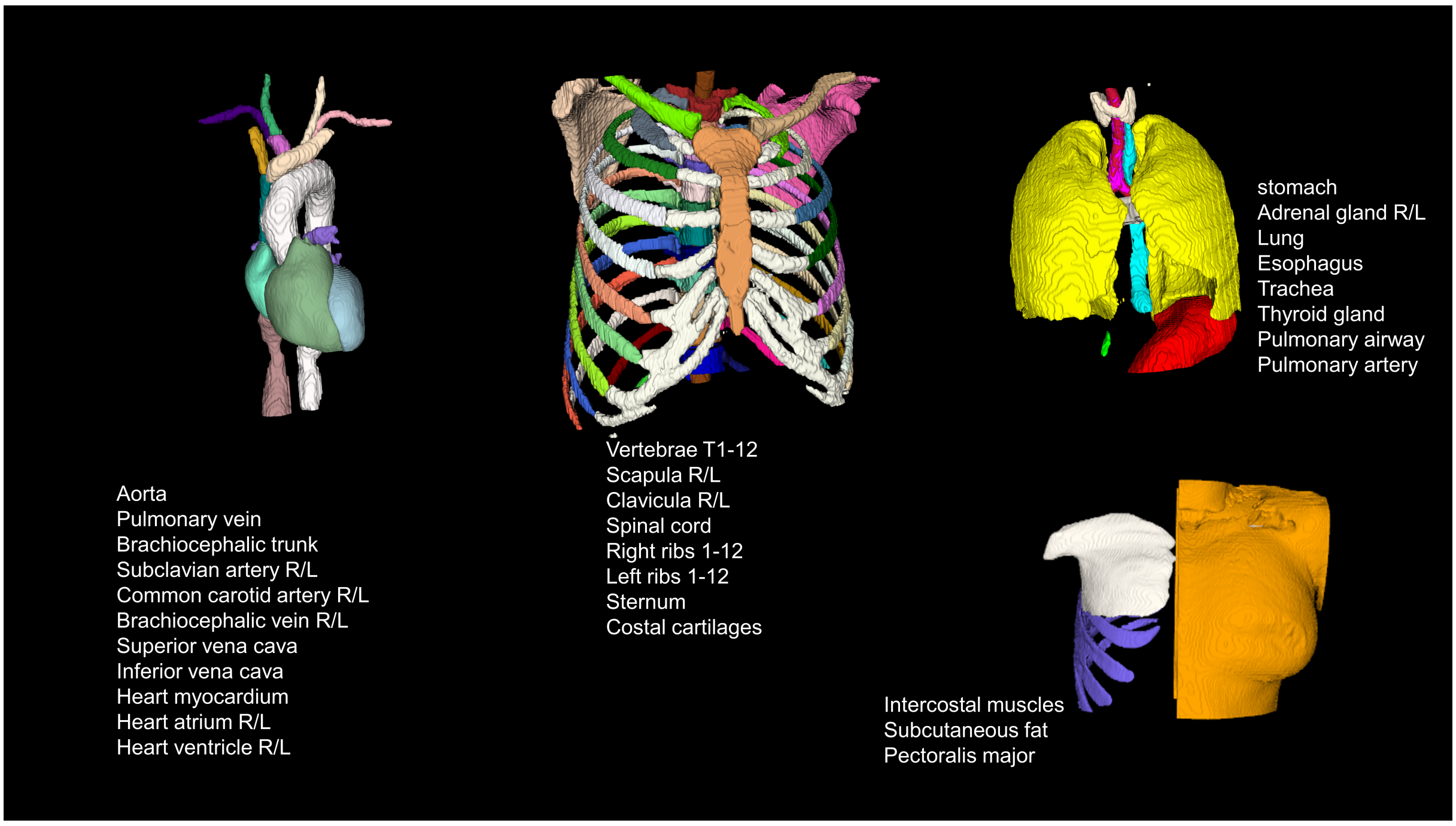

**Figure 3:** TotalChest anatomical coverage. The rendering illustrates structures within the 71-label set, including intercostal muscles, subcutaneous fat, and pectoralis major. Both lungs share a single label, reflecting the cross-segmental extent of pulmonary lesions and the difficulty of consistently delineating individual segments in severely diseased lungs. Colors distinguish displayed structures; this illustration is not an accuracy assessment.

Observed minus fitted values provided adjusted HU measurements.

Each group network contained 71 anatomical nodes. Spearman correlations of adjusted HU measurements across scans supplied edge weights. Spearman-based networks depend on the ranks of adjusted CT attenuation values rather than their absolute magnitudes and are insensitive to rank-preserving intensity transformations. Edges were retained when $|r| > 0.4$ and unadjusted $P < 0.05$, producing an undirected network. The magnitude cutoff was chosen as a pragmatic threshold between Cohen's medium (0.3) and large (0.5) correlation benchmarks to retain moderate-to-strong associations [14]. Correlation significance was assessed using an asymptotic $t$ approximation. Positive and negative edges represent concordant and opposite rank variation, respectively, rather than established physiological interactions.

Density was retained edges divided by $71 \times 70/2 = 2,485$ possible pairs. Average clustering summarized local clustering, and modularity described partitions from the Louvain algorithm [15]. Global metrics were compared descriptively. Degree was the number of retained edges incident to each node. For each disease-control comparison, group labels were permuted 1,000 times, networks reconstructed, and $\Delta k = k_{\text{healthy}} - k_{\text{disease}}$ recalculated. The empirical two-sided $P$ value was $(B + 1)/1,001$, where $B$ counted permutations at least as extreme as observed. FDR correction across 71 nodes identified degree differences at adjusted $P < 0.05$.

### *2.5.2. Correlation, community, and sensitivity analyses*

Correlation differences were assessed across all 2,485 pairs, including pairs below the network-entry threshold. The approximate Fisher comparison used

$$Z = \frac{\text{atanh}(r_{\text{healthy}}) - \text{atanh}(r_{\text{disease}})}{\sqrt{\dfrac{1}{n_{\text{healthy}} - 3} + \dfrac{1}{n_{\text{disease}} - 3}}}, \tag{1}$$

where $r$ and $n$ denote group correlation and sample size. Normal-approximation $P$ values were FDR-corrected across pairs within each disease-control comparison. Differences were $\Delta r = r_{\text{healthy}} - r_{\text{disease}}$. Adjusted Rand index (ARI) and normalized mutual information (NMI) compared disease-group and control community partitions; communities were treated as descriptive assignments.

An alternative network retained FDR-adjusted $P < 0.05$ without a minimum correlation magnitude. Another analysis adjusted partial Spearman correlations for age, sex, hypertension, diabetes, chronic heart failure, coronary heart disease, chronic kidney disease, malignant solid tumor, and chronic obstructive pulmonary disease, retaining the primary threshold. These analyses examined selected construction and covariate choices, without equalizing group sizes (Supplementary Methods S2–S3).

### *2.5.3. Intercostal muscle volume index*

Intercostal muscle volume (mL) was divided by body surface area (BSA) to obtain ICVI ($\text{mL/m}^2$). BSA used the Mosteller formula [16]:

$$\text{BSA (m}^2\text{)} = \sqrt{\frac{\text{height (cm)} \times \text{weight (kg)}}{3600}}. \tag{2}$$

The control distribution departed from normality in Shapiro–Wilk testing. Each disease group was compared with controls using the Mann–Whitney $U$ test. These comparisons were not adjusted for covariates. Supplementary Methods S4 and Table S6 provide supporting details.

# 3. Results

## 3.1. Dataset characteristics

The 192 expert-refined scans included 108 men and 84 women (age $54.3 \pm 16.2$ years). The unlabeled dataset included 2,059 men and 2,487 women (age $41.0 \pm 11.8$ years). The application cohort comprised 3,967 adults, including 1,907 men. Group demographics and recorded comorbidities are summarized in Table S3.

## 3.2. Segmentation performance

### *3.2.1. Comparisons across datasets*

Table 1 summarizes model comparisons. Across 60 shared structures in the 30 pathological internal scans, TotalChest achieved Dice $0.898 \pm 0.094$ and HD95 $6.41 \pm 6.46$ mm, compared with $0.828 \pm 0.116$ and $9.82 \pm 7.39$ mm for TotalSegmentator, and $0.845 \pm 0.112$ and $9.86 \pm 7.99$ mm for CADS. The pathological Dice comparison with TotalSegmentator yielded $P < 0.001$ after FDR correction. On 30 normal internal scans, mean Dice values were 0.920, 0.912, and 0.918, respectively.

On the 200-scan public TotalSegmentator benchmark, mean Dice was 0.916 for TotalChest, 0.939 for TotalSegmentator, and 0.922 for CADS. TotalChest therefore did not have the highest Dice on every dataset. On the separate COVID-19 dataset, whole-lung Dice was $0.981 \pm 0.014$, compared with $0.944 \pm 0.055$ and $0.960 \pm 0.042$; corresponding HD95 values were $3.31 \pm 1.77$, $6.01 \pm 7.43$, and $5.88 \pm 6.59$ mm. The example overlays in Figure 4 complement these quantitative summaries.

### *3.2.2. Structure-specific and training-stage results*

In the 71-label internal evaluation, mean Dice was 0.937 for intercostal muscles, 0.958 for subcutaneous fat, and 0.906 for pectoralis major. Lower values included 0.794 for pulmonary artery and 0.846 for right adrenal gland (Table S1). Performance therefore varied across structures despite the overall average.

On the combined 60-scan internal test, baseline, pseudo-label pre-trained, and final fine-tuned models achieved Dice $0.882 \pm 0.111$, $0.889 \pm 0.097$, and $0.901 \pm 0.092$. Corresponding HD95 values were $8.03 \pm 11.27$, $8.14 \pm 10.85$, and $6.89 \pm 9.42$ mm (Table S2). Fine-tuning yielded the highest mean Dice and lowest HD95 among the three training stages.

## 3.3. Application 1: anatomical association networks

Under primary selection, density was 0.353–0.366 in disease groups versus 0.345 in controls; clustering was 0.738–0.771 versus 0.720, and modularity was 0.111–0.149 versus 0.081 (Table S4). Pneumonia had the highest density and modularity; ARDS with sepsis had the highest clustering. Figure 5 shows the control network and Figures S2–S3 show disease networks.

Permutation testing identified 20, 12, 2, and 20 structures with degree differences in pneumonia, sepsis, ARDS, and ARDS with sepsis, respectively (Table 2). Several cardiovascular structures had higher degree relative to controls. Lung degree fell from 7 to 2 in pneumonia and ARDS with sepsis. ARDS degree differences were limited to the left atrium and left

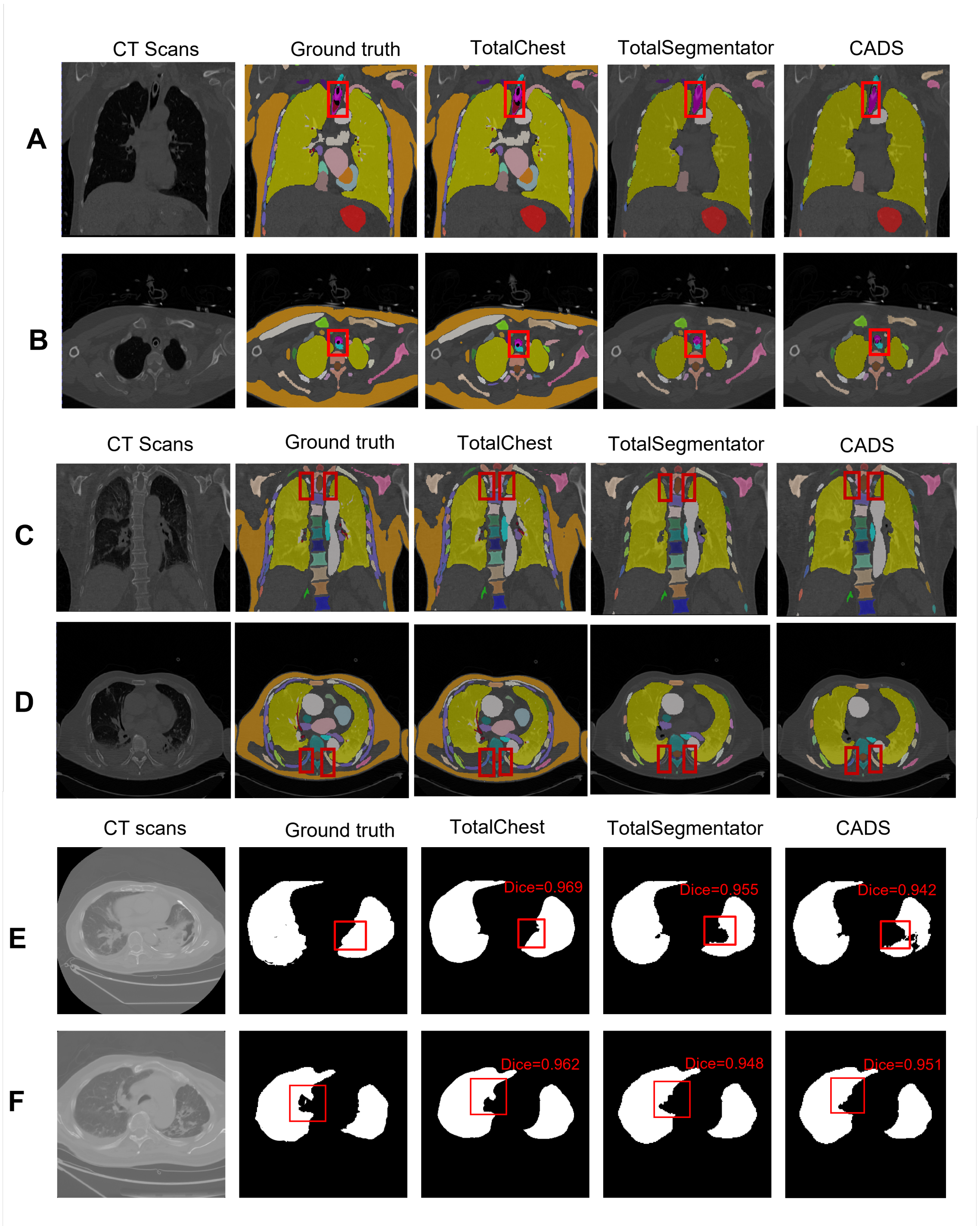

**Figure 4:** Representative segmentation comparisons. Columns show CT, reference masks, TotalChest, TotalSegmentator, and CADS. Panels A–D show thoracic overlays; E–F show lung masks with displayed Dice values. Red boxes indicate selected regions for visual comparison. These examples illustrate the supplied outputs; aggregate comparisons are reported in Table 1.

**Table 1**
Segmentation performance across datasets and models.

| Dataset | Metric | TotalChest | TotalSegmentator | CADS |
|---|---|---|---|---|
| Internal pathological ($n = 30$) | Dice | $0.898 \pm 0.094$ | $0.828 \pm 0.116$ | $0.845 \pm 0.112$ |
| | HD95 (mm) | $6.41 \pm 6.46$ | $9.82 \pm 7.39$ | $9.86 \pm 7.99$ |
| Internal normal ($n = 30$) | Dice | $0.920 \pm 0.084$ | $0.912 \pm 0.094$ | $0.918 \pm 0.067$ |
| | HD95 (mm) | $5.41 \pm 4.20$ | $5.47 \pm 6.12$ | $5.77 \pm 5.96$ |
| Public TotalSegmentator ($n = 200$) | Dice | $0.916 \pm 0.089$ | $0.939 \pm 0.048$ | $0.922 \pm 0.042$ |
| | HD95 (mm) | $5.67 \pm 6.38$ | $5.37 \pm 6.03$ | $5.53 \pm 6.10$ |
| Public COVID-19 ($n = 20$) | Lung Dice | $0.981 \pm 0.014$ | $0.944 \pm 0.055$ | $0.960 \pm 0.042$ |
| | Lung HD95 (mm) | $3.31 \pm 1.77$ | $6.01 \pm 7.43$ | $5.88 \pm 6.59$ |

Values are mean ± between-scan SD. Internal and public TotalSegmentator comparisons use 60 shared thoracic structures; COVID-19 comparisons use lung masks only. For each scan, scores are averaged across present and evaluable labels before summarizing across scans. The two internal subsets together form the 60-scan test. The 71-label training-stage results are reported separately in Table S2. No model-comparison significance is inferred from these summary values.

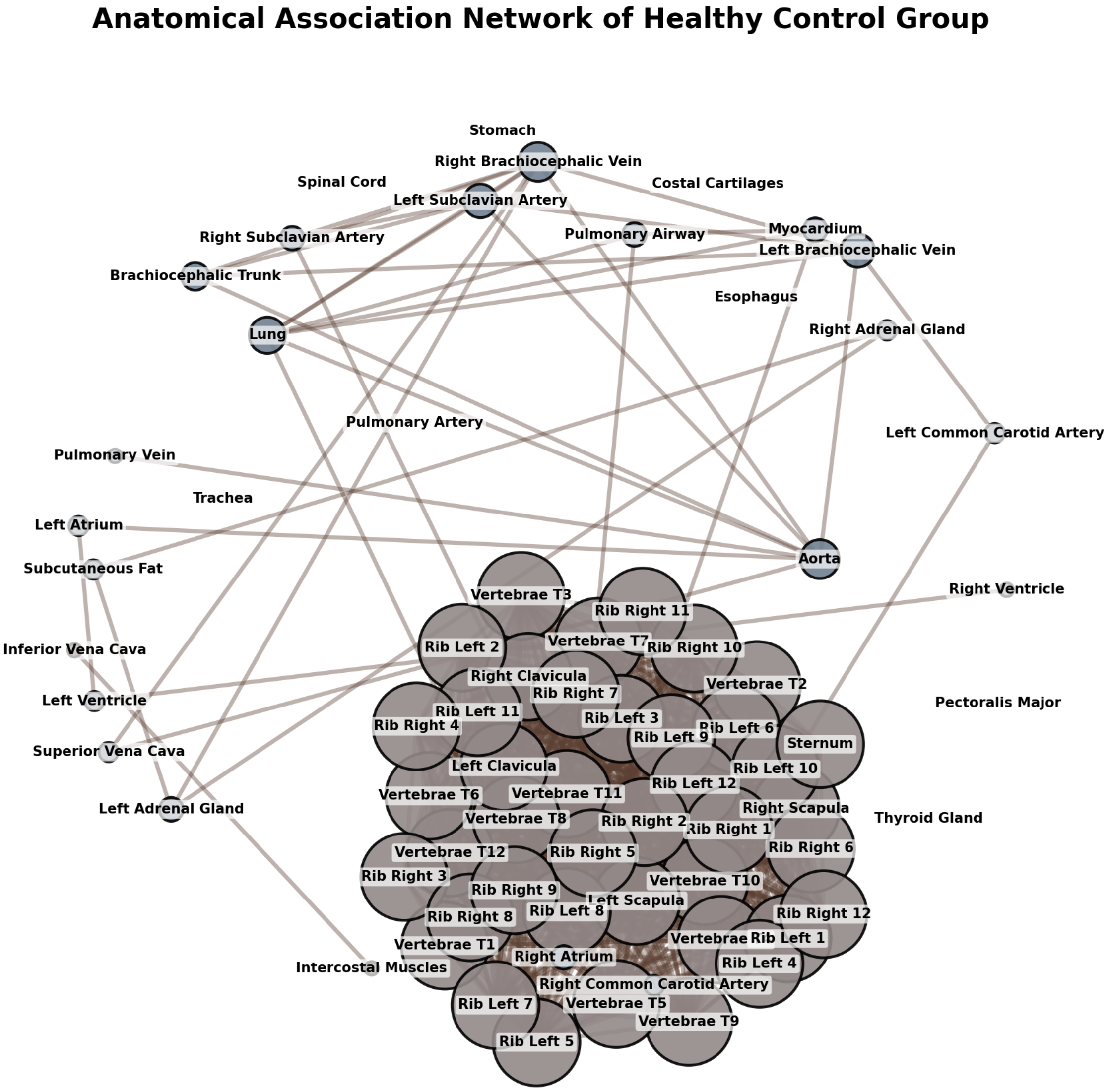

**Figure 5:** Anatomical association network in healthy controls. The 71 nodes represent segmented structures and node size denotes degree. Edges satisfy $|r| > 0.4$ and unadjusted $P < 0.05$ for age- and sex-adjusted attenuation correlations. Density is 0.345, clustering 0.720, and modularity 0.081. The layout represents statistical associations.

**Table 2**
Structures with significant node-degree differences relative to healthy controls.

| Structure | Pneumonia | Sepsis | ARDS | ARDS+sepsis |
| --- | --- | --- | --- | --- |
| Left Rib 11 | ↑ (40→41) | — | — | — |
| Right Rib 10 | ↑ (40→41) | — | — | — |
| Right Rib 11 | ↑ (40→41) | — | — | — |
| Vertebrae T11 | — | — | — | ↑ (40→41) |
| Vertebrae T6 | — | — | — | ↑ (40→41) |
| Right Brachiocephalic Vein | ↓ (8→1) | ↓ (8→1) | — | ↓ (8→1) |
| Lungs | ↓ (7→2) | — | — | ↓ (7→2) |
| Left Brachiocephalic Vein | — | — | — | ↓ (6→1) |
| Myocardium | ↑ (3→7) | — | — | ↑ (3→7) |
| Right Atrium | ↑ (3→11) | ↑ (3→7) | — | ↑ (3→8) |
| Pulmonary Airway | ↓ (3→0) | — | — | ↓ (3→1) |
| Right Adrenal Gland | ↓ (2→1) | — | — | — |
| Right Common Carotid Artery | ↑ (2→7) | ↑ (2→7) | — | ↑ (2→5) |
| Left Common Carotid Artery | ↑ (2→12) | — | — | ↑ (2→9) |
| Superior Vena Cava | ↑ (2→8) | ↑ (2→5) | — | — |
| Left Atrium | ↑ (2→10) | ↑ (2→10) | ↑ (2→8) | ↑ (2→10) |
| Left Ventricle | ↑ (2→9) | ↑ (2→4) | ↑ (2→6) | ↑ (2→9) |
| Subcutaneous Fat | — | ↑ (2→3) | — | — |
| Pulmonary Vein | ↑ (1→9) | ↑ (1→8) | — | ↑ (1→12) |
| Inferior Vena Cava | ↑ (1→8) | ↑ (1→5) | — | ↑ (1→6) |
| Right Ventricle | ↑ (1→9) | ↑ (1→9) | — | ↑ (1→9) |
| Intercostal Muscles | — | — | — | ↑ (1→3) |
| Spinal Cord | ↑ (0→16) | — | — | ↑ (0→3) |
| Pulmonary Artery | ↑ (0→3) | ↑ (0→3) | — | ↑ (0→2) |
| Pectoralis Major | ↑ (0→7) | — | — | ↑ (0→4) |
| Costal Cartilages | — | ↑ (0→1) | — | ↑ (0→1) |

Arrows show the disease-versus-control direction. Parentheses give healthy → disease degree. A dash indicates that a significant degree difference was not listed. Nodes satisfy FDR-adjusted $P < 0.05$ in at least one comparison. FDR, false discovery rate.

ventricle; intercostal muscle degree increased in ARDS with sepsis, not pneumonia.

FDR-adjusted pairwise comparisons identified 743, 719, 416, and 876 differing correlations in the respective disease groups. Selected pairs appear in Table 3. In pneumonia, myocardium–pulmonary artery correlation was 0.30 in controls and 0.70 in disease; right adrenal–pulmonary artery correlation was $-0.22$ and 0.35. Sepsis had 39 differing correlations involving the right adrenal gland despite no significant degree difference for that node. Its inferior vena cava correlation was 0.101 in controls and 0.319 in sepsis.

ARI values were 0.833–0.883 and NMI values 0.740–0.805 (Table S5), indicating substantial partition similarity alongside differences. Under significance-only selection, controls instead had the highest density (0.775 versus 0.505–0.636) and clustering (0.831 versus 0.792–0.809). Modularity remained numerically higher in disease groups (0.153–0.235 versus 0.077). Additional comorbidity adjustment yielded degrees highly correlated with the primary analysis ($r \geq 0.93$, $P < 0.001$; Supplementary Methods S3).

## 3.4. Application 2: intercostal muscle volume index

ICVI was lower in all four disease groups than in controls (all unadjusted $P < 0.001$; Figure 6; Table S6), demonstrating a consistent pattern of lower body surface area–normalized intercostal muscle volume across the evaluated disease groups. Median ICVI was 257.3 $mL/m^2$ (interquartile range, 220.5–313.3) in controls and 225.0 $mL/m^2$ (196.1–290.3) in sepsis.

**Table 3**
Selected structure pairs with significant correlation differences relative to controls.

| Structure pair (group) | $r_{\text{healthy}}$ | $r_{\text{disease}}$ | $\Delta r$ | Adjusted $P$ |
| --- | --- | --- | --- | --- |
| Myocardium – Pulmonary Artery (Pneumonia) | 0.30 | 0.70 | - 0.40 | $<.001$ |
| Right Adrenal – Pulmonary Artery (Pneumonia) | - 0.22 | 0.35 | - 0.57 | $<.001$ |
| Right adrenal – IVC (Sepsis) | 0.10 | 0.32 | - 0.22 | $<.001$ |

$\Delta r = r_{\text{healthy}} - r_{\text{disease}}$. All listed $P$ values are FDR-adjusted. The pairwise analysis includes correlations below the network-entry magnitude cutoff. IVC, inferior vena cava.

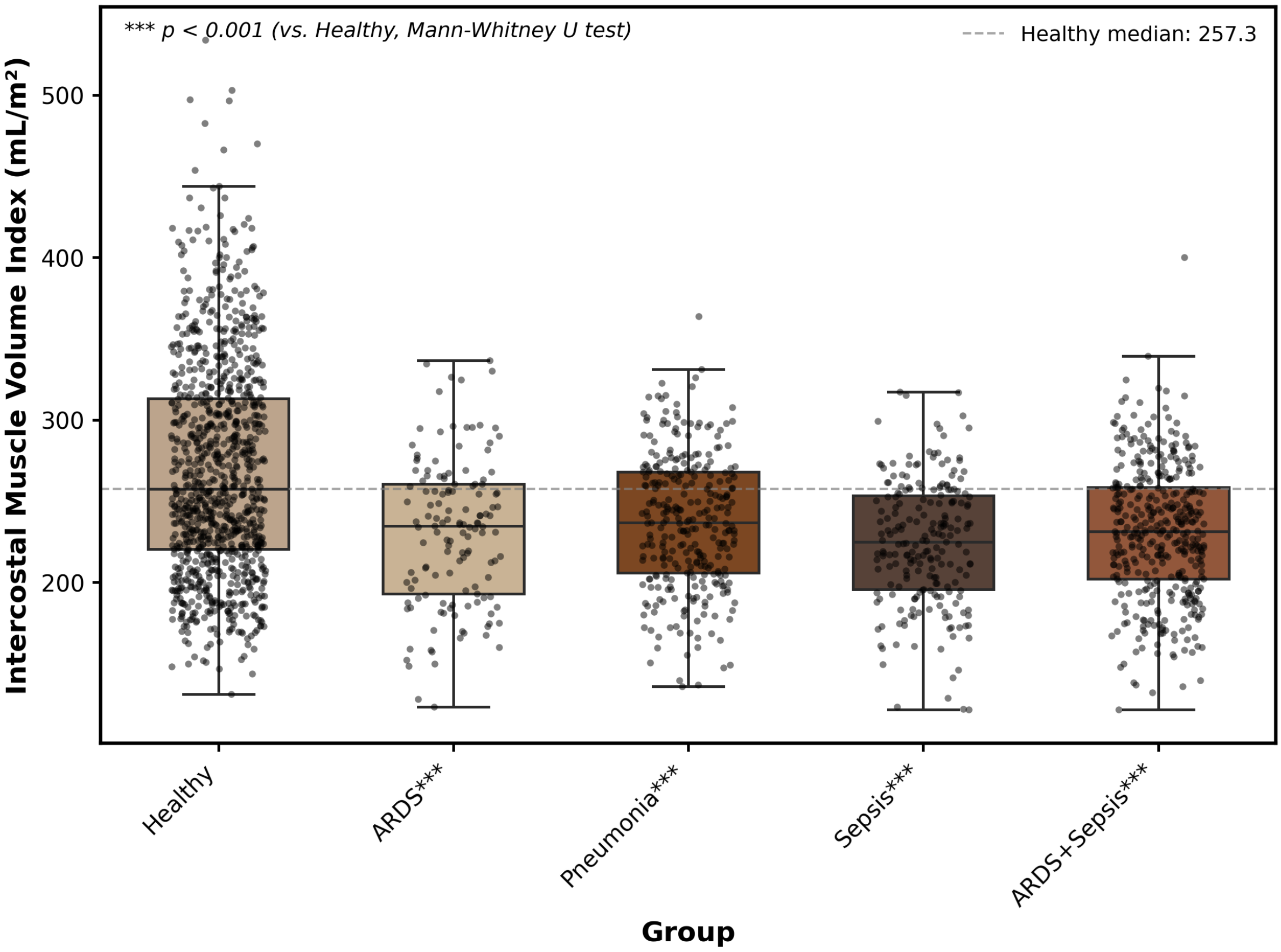

**Figure 6:** Intercostal muscle volume index (ICVI). Boxes show medians and interquartile ranges; whiskers extend to values within 1.5 times that range. Points show scan-level values. The dashed line is the control median (257.3 $mL/m^2$). Sample sizes are 2,230 controls, 189 ARDS, 455 pneumonia, 410 sepsis, and 683 ARDS with sepsis. Asterisks denote unadjusted $P < 0.001$ versus controls (Mann–Whitney $U$ test).

## 4. Discussion

### 4.1. Model development and evaluation

TotalChest demonstrated robust multi-structure segmentation across normal and pathological chest CT scans, achieving a mean Dice coefficient of 0.901 in the combined internal test set. By combining expert-refined annotations with staged pseudo-label training, the model supports automated delineation of 71 anatomical structures and extraction of quantitative measurements. Application to a three-center cohort of 3,967 adults revealed disease-associated differences in anatomical attenuation networks and lower intercostal muscle volume indices across all four disease groups. These findings support TotalChest as a practical tool for large-scale quantitative chest CT analysis.

Pseudo-label pre-training increased mean Dice, while subsequent fine-tuning further improved Dice and reduced HD95. These findings support combining pseudo-label training with expert-annotated fine-tuning to improve segmentation performance. TotalChest achieved higher mean Dice than TotalSegmentator and CADS on the pathological internal and COVID-19 lung evaluations, with scores of 0.898 and 0.981, respectively. TotalSegmentator achieved the highest Dice on the public TotalSegmentator benchmark. These findings support TotalChest's robust segmentation performance in pathological chest CT and its suitability for subsequent quantitative analysis. However, these comparisons depend on the shared labels and dataset provenance, including potential overlap with comparator development data. Structure-specific errors, particularly in adrenal glands and pulmonary arteries, may affect downstream quantitative analyses[17].

Existing tools already provide extensive anatomical and body-composition coverage [5–7]. Prompt-based models such as MedSAM offer another approach to medical segmentation [18]; TotalChest instead predicts its predefined labels without case-specific prompts during inference. This workflow distinction is not an accuracy comparison, and those models were not benchmarked here.

## 4.2. Interpretation of the applications

Attenuation networks characterize group-level, rank-based associations among anatomical structures. Motivated by physiological network research [10], this approach extends quantitative CT analysis from individual structures to patterns of association across multiple organ systems.

Global network metrics, node degree, and pairwise correlations provided complementary descriptions of disease-associated network differences. Several cardiovascular structures had higher node degrees than in controls, while lung degree was lower in pneumonia and ARDS with sepsis. Pairwise analysis identified additional differences beyond connection counts. In sepsis, 39 correlations involving the right adrenal gland differed from controls despite no significant difference in its node degree. This finding illustrates how associations can differ in magnitude without changing the number of connections retained by the network threshold.

The alternative edge-selection analysis further distinguished threshold-dependent patterns from features shared across the two network constructions. Under the primary criterion, disease groups had numerically higher density and clustering coefficients than controls; under significance-only selection, controls had the highest values. Modularity remained numerically higher in disease groups under both criteria, indicating more pronounced community structure in the corresponding networks. Meanwhile, ARI values of 0.833–0.883 and NMI values of 0.740–0.805 under the primary criterion showed substantial similarity between disease and control community partitions. Together, these results describe group differences in connectivity and community structure alongside broadly shared anatomical association patterns.

ICVI analysis demonstrated the value of TotalChest for automated muscle quantification. All four disease groups had lower ICVI than healthy controls, with median values of 225.0 mL/mš in sepsis and 257.3 mL/mš in controls. Growing interest in respiratory muscle imaging provides a rationale for assessing chest-wall musculature alongside pulmonary abnormalities [8, 19]. By combining intercostal muscle segmentation with body surface area normalization, the workflow provides a body-size–indexed volumetric measure for cohort comparisons. This application complements attenuation-based network analysis and supports large-scale quantitative assessment of thoracic anatomy and body composition.

## 4.3. Limitations

First, the retrospective, cross-sectional design is susceptible to selection bias and residual confounding. Differences in demographics, disease severity, treatment, and acquisition conditions may influence group comparisons despite adjustment for recorded covariates. The observed associations do not establish causality or disease specificity.

Second, model development relied on 192 expert-refined scans, and pseudo-labels may retain systematic teacher errors. The internal pathological test subset contained only 30 scans. Although independent of training, the internal test set also informed confidence-threshold selection. Comparator evaluations were restricted to shared labels, and COVID-19 assessment covered only the lungs. Potential overlap between public benchmarks and comparator development data also warrants consideration, and prompt-based models were not evaluated.

Third, network findings depend on sample size and construction choices. Density and clustering rankings reversed under the alternative edge-selection criterion, while equal-size resampling and repeated stability analyses were not performed. Fisher-based comparisons of Spearman correlations are approximate, and community assignments depend on algorithm settings. Higher modularity under both criteria does not establish overall network stability or external reproducibility.

Fourth, both applications depend on the segmentation workflow and are susceptible to measurement errors. Attenuation biases may affect network estimates, whereas anatomical coverage, voxel volume, and body-size normalization may influence ICVI. Whole-lung averaging obscures regional abnormalities, and cross-center measurement reproducibility was not separately established.

Finally, attenuation correlations and graph communities describe group-level statistical associations rather than demonstrated physiological interactions or functional modules. Their biological interpretation requires further validation, and individual-level diagnostic, prognostic, or treatment-selection utility was not evaluated.

# 5. Conclusion

TotalChest enables automated segmentation of 71 anatomical structures on chest CT, with robust performance across normal and pathological scans. Application to a three-center cohort of 3,967 adults identified disease-associated differences in anatomical attenuation networks and lower intercostal muscle volume indices across all four disease groups relative to healthy controls. These findings support TotalChest as a scalable tool for integrating multi-structure segmentation with quantitative analysis of thoracic anatomy.

## CRediT authorship contribution statement

**Hanzhe Li:** Conceptualization, Methodology, Software, Validation, Visualization, Writing – original draft.

**Lin Fu:** Conceptualization, Data curation, Validation, Visualization, Writing – original draft.

**Xinyi Chen:** Conceptualization, Data curation, Validation, Visualization, Writing – original draft.

**Xin-Gui Peng:** Conceptualization, Formal analysis, Validation, Resources, Project administration, Writing – review & editing.

**Ziwei Nie:** Conceptualization, Methodology, Formal analysis, Validation, Visualization, Supervision, Project administration, Funding acquisition, Writing – review & editing.

## Acknowledgements

### Funding

This work was supported partly by the National Natural Science Foundation of China (grants 12431018, 12301661) and partly by Jiangsu Commission of Health (Grant K2024016).

### Ethics approval and consent to participate

This retrospective multicenter study was conducted in accordance with the Declaration of Helsinki and approved by the Institutional Review Board of Zhongda Hospital, Southeast University (approval no. 2024ZDSYLL060-P01;). The requirement for written informed consent was waived owing to the retrospective study design and the use of fully de-identified patient data.

## Data availability

The raw imaging data are not publicly available due to confidentiality and ethical restrictions. The trained model, packaged as a standalone application, is publicly accessible on Zenodo at https://doi.org/10.5281/zenodo.24105872.

### Competing interests

The authors declare no conflicts of interest.

## Declaration of generative AI and AI-assisted technologies

The authors used Codex (OpenAI) to assist with language polishing of the manuscript. All resulting text was reviewed and revised by the authors, who verified its accuracy and remain responsible for the final article.

## References

[1] Gillies, R.J., Kinahan, P.E., Hricak, H., 2016. Radiomics: Images Are More than Pictures, They Are Data. Radiology 278, 563–577. doi:10.1148/radiol.2015151169.

[2] Singer, M., Deutschman, C.S., Seymour, C.W., Shankar-Hari, M., Annane, D., Bauer, M., Bellomo, R., Bernard, G.R., Chiche, J.D., Coopersmith, C.M., Hotchkiss, R.S., Levy, M.M., Marshall, J.C., Martin, G.S., Opal, S.M., Rubenfeld, G.D., van der Poll, T., Vincent, J.L., Angus, D.C., 2016. The Third International Consensus Definitions for Sepsis and Septic Shock (Sepsis-3). JAMA 315, 801–810. doi:10.1001/jama.2016.0287.

[3] Matthay, M.A., Zemans, R.L., Zimmerman, G.A., Arabi, Y.M., Beitler, J.R., Mercat, A., Herridge, M., Randolph, A.G., Calfee, C.S., 2019. Acute respiratory distress syndrome. Nat. Rev. Dis. Primers 5, 18. doi:10.1038/s41572-019-0069-0.

[4] Isensee, F., Jaeger, P.F., Kohl, S.A.A., Petersen, J., Maier-Hein, K.H., 2021. nnU-Net: a self-configuring method for deep learning-based biomedical image segmentation. Nat. Methods 18, 203–211. doi:10.1038/s41592-020-01008-z.

[5] Wasserthal, J., Breit, H.C., Meyer, M.T., Pradella, M., Hinck, D., Sauter, A.W., Heye, T., Boll, D.T., Cyriac, J., Yang, S.,

Bach, M., Segeroth, M., 2023. TotalSegmentator: Robust Segmentation of 104 Anatomic Structures in CT Images. Radiol. Artif. Intell. 5, e230024. doi:10.1148/ryai.230024.

[6] Xu, M., Navarro, F., Fritsak, M., Hamamci, I.E., Shit, S., Wittmann, B., Er, S., Christ, S.M., de la Rosa, E., Deseoe, J., Graf, R., Möller, H., Sekuboyina, A., Peeken, J.C., Becker, S.S., Baldini, G., Haubold, J., Nensa, F., Hosch, R., Mirajkar, N., Khalid, S., Zachow, S., Weber, M.A., Langs, G., Wasserthal, J., Ozdemir, M.K., Fedorov, A., Kikinis, R., Tanadini-Lang, S., Kirschke, J.S., Combs, S.E., Amiranashvili, T., Menze, B., 2026. CADS: a comprehensive anatomical dataset and segmentation for whole-body anatomy in computed tomography. Nat. Commun. doi:10.1038/s41467-026-78732-1. Published online 28 October 2026.

[7] Graf, R., Platzek, P., Riedel, E.O., Ramschütz, C., Starck, S., Möller, H.K., Atad, M., Völzke, H., Bülow, R., Schmidt, C.O., Rüdebusch, J., Jung, M., Reisert, M., Weiss, J., Löffler, M.T., Bamberg, F., Wiestler, B., Paetzold, J.C., Rueckert, D., Kirschke, J.S., 2026. VIBESegmentator: full body MRI segmentation for the NAKO and UK Biobank. Eur. Radiol. 36, 2548–2562. doi:10.1007/s00330-025-12035-9.

[8] Choi, I., Choi, J., Yong, H.S., Yang, Z., 2024. Deep learning-based respiratory muscle segmentation as a potential imaging biomarker for respiratory function assessment. PLOS ONE 19, e0306789. doi:10.1371/journal.pone.0306789.

[9] Bullmore, E., Sporns, O., 2009. Complex brain networks: graph theoretical analysis of structural and functional systems. Nat. Rev. Neurosci. 10, 186–198. doi:10.1038/nrn2575.

[10] Asada, T., Doi, K., Inokuchi, R., Hayase, N., Yamamoto, M., Morimura, N., 2019. Organ system network analysis and biological stability in critically ill patients. Crit. Care 23, 83. doi:10.1186/s13054-019-2376-y.

[11] von Elm, E., Altman, D.G., Egger, M., Pocock, S.J., Gøtzsche, P.C., Vandenbroucke, J.P., for the STROBE Initiative, 2007. The Strengthening the Reporting of Observational Studies in Epidemiology (STROBE) Statement: Guidelines for Reporting Observational Studies. PLoS Med. 4, e296. doi:10.1371/journal.pmed.0040296.

[12] ARDS Definition Task Force, 2012. Acute respiratory distress syndrome: the Berlin definition. JAMA 307, 2526–2533. doi:10.1001/jama.2012.5669.

[13] Benjamini, Y., Hochberg, Y., 1995. Controlling the False Discovery Rate: A Practical and Powerful Approach to Multiple Testing. J. R. Stat. Soc. Ser. B 57, 289–300. doi:10.1111/j.2517-6161.1995.tb02031.x.

[14] Cohen, J., 1992. A power primer. Psychol. Bull. 112, 155–159. doi:10.1037/0033-2909.112.1.155.

[15] Blondel, V.D., Guillaume, J.L., Lambiotte, R., Lefebvre, E., 2008. Fast unfolding of communities in large networks. J. Stat. Mech. 2008, P10008. doi:10.1088/1742-5468/2008/10/P10008.

[16] Mosteller, R.D., 1987. Simplified Calculation of Body-Surface Area. N. Engl. J. Med. 317, 1098. doi:10.1056/NEJM198710223171717.

[17] Bluemke, D.A., Moy, L., Bredella, M.A., Ertl-Wagner, B.B., Fowler, K.J., Goh, V.J., Halpern, E.F., Hess, C.P., Schiebler, M.L., Weiss, C.R., 2020. Assessing Radiology Research on Artificial Intelligence: A Brief Guide for Authors, Reviewers, and Readers—From the Radiology Editorial Board. Radiology 294, 487–489. doi:10.1148/radiol.2019192515.

[18] Ma, J., He, Y., Li, F., Han, L., You, C., Wang, B., 2024. Segment anything in medical images. Nat. Commun. 15, 654. doi:10.1038/s41467-024-44824-z.

[19] Dres, M., Doorduin, J., Boussouar, S., Bachasson, D., 2025. Advancements in imaging techniques for monitoring the respiratory muscles. Crit. Care 29, 110. doi:10.1186/s13054-025-05339-1.

# Supplementary Material

TotalChest: An Automatic 71-Structure Segmentation Model for Chest CT with Application to Anatomical Network Analysis

## Supplementary Methods S1. Annotation and model training

This supplement provides annotation and training details (S1), anatomical attenuation network methods and results (S2), sensitivity analyses (S3), intercostal muscle volume index analyses (S4), and dataset information (S5). Supporting results are presented in Tables S1–S7 and Figures S1–S3.

### S1.1 Initial label generation

Initial labels were generated using seven specialized nnU-Net models [R1] for intercostal muscles (189 scans), lungs with pathological findings (50), cardiac substructures (556), subcutaneous fat (42), pectoralis major (46), pulmonary airway (ATM’22, 280), and pulmonary artery (PARSE 2022, 100), together with TotalSegmentator v1.5. Segmentation inputs were resampled to 1.5-mm isotropic resolution, clipped to [−1024, 1024] HU, and Z-score normalized. Attenuation measurements were obtained on the HU scale.

### S1.2 Label fusion and expert refinement

Each model was applied to the 192 development scans to generate hard masks from the argmax of its softmax probabilities. Overlapping predictions were resolved using a priority ranking based on validation Dice coefficients, and two experts manually refined the fused labels. Both lungs formed a single label because lesions often cross bronchopulmonary segment boundaries and individual segments are difficult to delineate consistently in severely diseased lungs.

### S1.3 TotalChest architecture and hyperparameters

The TotalChest training stages used the nnU-Net 2.0 three-dimensional full-resolution architecture with a patch size of $64 \times 160 \times 160$ voxels, batch size of 2, and combined Dice and cross-entropy loss (weight 0.5 each). Optimization used stochastic gradient descent with Nesterov momentum of 0.99, weight decay of $3 \times 10^{-5}$, an initial learning rate of 0.01 (0.001 for fine-tuning), polynomial decay, and standard augmentation. Gradient clipping was set to 1.0. Training used a single NVIDIA A100 GPU with 40 GB memory.

### S1.4 Three-stage training

Stage 1 (Model1). The baseline model was trained on the 192 expert-refined scans using five-fold cross-validation, with up to 1,000 epochs per fold and an initial learning rate of 0.01. Validation-based early stopping typically occurred at 800–900 epochs. The fold ensemble generated pseudo-labels for the unlabeled scans.

Stage 2 (Model2). The ensemble assigned the class with the highest softmax probability to each voxel in the 4,546 unlabeled scans. A confidence threshold of 0.7 retained high-confidence pseudo-labels; lower-confidence voxels were excluded from supervision. Model2 was trained from scratch using the Stage 1 hyperparameters as a single model without cross-validation.

Stage 3 (TotalChest). Model2 was fine-tuned on the 192 expert-refined scans with its encoder frozen and decoder parameters updated. The initial learning rate was 0.001. Training was limited to 500 epochs and stopped after 50 epochs without improved validation Dice, typically at 300–400 epochs. Performance across stages is summarized in Table S2.

## S1.5 Pseudo-label confidence threshold

Confidence thresholds of 0.5, 0.6, 0.7, 0.8, and 0.9 were compared using pseudo-labels for the 4,546 unlabeled scans. For each threshold, a separate Model2 was trained and fine-tuned. Evaluation on the combined internal test set yielded mean Dice coefficients of 0.879, 0.890, 0.897, 0.892, and 0.871, respectively; 0.7 gave the highest value. This threshold-selection experiment is reported separately from the training-stage comparison in Table S2.

## S1.6 Stage comparison

Mean Dice increased from 0.882 to 0.889 after pseudo-label pre-training and to 0.901 after fine-tuning. Corresponding 95th-percentile Hausdorff distances (HD95) were 8.03, 8.14, and 6.89 mm. The fine-tuned model achieved the highest mean Dice and lowest HD95 among the three stages (Table S2).

## S1.7 Evaluation datasets and metric aggregation

Evaluation used a combined internal test set of 60 scans (30 pathological and 30 normal), a random subset of 200 public TotalSegmentator scans, and 20 public COVID-19 scans. The internal and COVID-19 scans were independent of training. Dataset roles are summarized in Table S7.

For each scan, Dice and 95th-percentile Hausdorff distance (HD95, mm) were averaged across present and evaluable structures. The mean and between-scan SD were then calculated from these scan-level averages, with equal weight for each scan. Structure-specific Dice values summarize eligible scans for each label (Table S1).

Training-stage evaluation used the 71-label set. Comparisons with TotalSegmentator and CADS used 60 shared thoracic structures on the internal and public TotalSegmentator datasets, and lung masks on the COVID-19 dataset. Main-text Table 1 reports these model comparisons; Figure S1 provides representative TotalChest segmentations.

## S1.8 Statistical comparison

Paired model comparisons used two-sided Wilcoxon signed-rank tests with false discovery rate (FDR) correction. On the pathological internal subset, TotalChest achieved Dice $0.898 \pm 0.094$ and HD95 $6.41 \pm 6.46$ mm across the 60 shared structures. The Dice comparison with TotalSegmentator yielded FDR-adjusted $P < 0.001$ (main-text Table 1).

**Table S1. TotalChest segmentation performance for 71 structures on the combined internal test set (60 scans).**

| No. | Anatomy Structure Name | Dice Coefficient | No. | Anatomy Structure Name | Dice Coefficient |
|---|---|---|---|---|---|
| 1 | Stomach | 0.941 ± 0.053 | 37 | Rib left 2 | 0.887 ± 0.082 |
| 2 | Right adrenal gland | 0.846 ± 0.103 | 38 | Rib left 3 | 0.890 ± 0.091 |
| 3 | Left adrenal gland | 0.851 ± 0.110 | 39 | Rib left 4 | 0.884 ± 0.102 |
| 4 | Lung | 0.981 ± 0.012 | 40 | Rib left 5 | 0.887 ± 0.091 |
| 5 | Esophagus | 0.873 ± 0.092 | 41 | Rib left 6 | 0.897 ± 0.099 |
| 6 | Trachea | 0.801 ± 0.127 | 42 | Rib left 7 | 0.901 ± 0.082 |
| 7 | Thyroid gland | 0.878 ± 0.093 | 43 | Rib left 8 | 0.906 ± 0.069 |
| 8 | Vertebrae T12 | 0.916 ± 0.035 | 44 | Rib left 9 | 0.894 ± 0.081 |
| 9 | Vertebrae T11 | 0.906 ± 0.057 | 45 | Rib left 10 | 0.887 ± 0.072 |
| 10 | Vertebrae T10 | 0.895 ± 0.078 | 46 | Rib left 11 | 0.882 ± 0.079 |
| 11 | Vertebrae T9 | 0.885 ± 0.088 | 47 | Rib left 12 | 0.879 ± 0.104 |
| 12 | Vertebrae T8 | 0.895 ± 0.091 | 48 | Rib right 1 | 0.898 ± 0.073 |
| 13 | Vertebrae T7 | 0.908 ± 0.063 | 49 | Rib right 2 | 0.892 ± 0.086 |
| 14 | Vertebrae T6 | 0.907 ± 0.071 | 50 | Rib right 3 | 0.901 ± 0.073 |
| 15 | Vertebrae T5 | 0.893 ± 0.093 | 51 | Rib right 4 | 0.903 ± 0.069 |
| 16 | Vertebrae T4 | 0.885 ± 0.104 | 52 | Rib right 5 | 0.898 ± 0.088 |
| 17 | Vertebrae T3 | 0.902 ± 0.069 | 53 | Rib right 6 | 0.897 ± 0.090 |
| 18 | Vertebrae T2 | 0.910 ± 0.062 | 54 | Rib right 7 | 0.892 ± 0.074 |
| 19 | Vertebrae T1 | 0.905 ± 0.083 | 55 | Rib right 8 | 0.883 ± 0.101 |
| 20 | Aorta | 0.961 ± 0.013 | 56 | Rib right 9 | 0.879 ± 0.103 |
| 21 | Pulmonary vein | 0.850 ± 0.110 | 57 | Rib right 10 | 0.881 ± 0.106 |
| 22 | Brachiocephalic trunk | 0.891 ± 0.092 | 58 | Rib right 11 | 0.881 ± 0.095 |
| 23 | Right subclavian artery | 0.850 ± 0.121 | 59 | Rib right 12 | 0.842 ± 0.118 |
| 24 | Left subclavian artery | 0.849 ± 0.129 | 60 | Sternum | 0.944 ± 0.032 |
| 25 | Right common carotid artery | 0.846 ± 0.103 | 61 | Costal cartilages | 0.904 ± 0.076 |
| 26 | Left common carotid artery | 0.854 ± 0.098 | 62 | Intercostal muscles | 0.937 ± 0.029 |
| 27 | Left brachiocephalic vein | 0.883 ± 0.076 | 63 | Subcutaneous fat | 0.958 ± 0.020 |
| 28 | Right brachiocephalic vein | 0.897 ± 0.083 | 64 | Myocardium | 0.929 ± 0.043 |
| 29 | Superior vena cava | 0.931 ± 0.046 | 65 | Left atrium | 0.961 ± 0.023 |
| 30 | Inferior vena cava | 0.908 ± 0.077 | 66 | Right atrium | 0.952 ± 0.019 |
| 31 | Left scapula | 0.924 ± 0.054 | 67 | Left ventricle | 0.958 ± 0.030 |
| 32 | Right scapula | 0.923 ± 0.060 | 68 | Right ventricle | 0.951 ± 0.034 |
| 33 | Left clavicula | 0.947 ± 0.027 | 69 | Pulmonary airway | 0.860 ± 0.105 |

| No. | **Anatomy Structure Name** | **Dice Coefficient** | No. | **Anatomy Structure Name** | **Dice Coefficient** |
| --- | --- | --- | --- | --- | --- |
| 34 | Right clavicula | 0.940 ± 0.031 | 70 | Pulmonary artery | 0.794 ± 0.163 |
| 35 | Spinal cord | 0.932 ± 0.050 | 71 | Pectoralis major | 0.906 ± 0.060 |
| 36 | Rib left 1 | 0.895 ± 0.082 | | | |

Note: Values are mean Dice ± between-scan SD for each structure on the 60-scan combined internal test set (30 pathological and 30 normal scans). Overall metric aggregation is described in Section S1.7. The lung label combines both lungs.

**Table S2. Segmentation metrics across the three training stages.**

| Model | Description | Mean DSC | Mean HD95 (mm) |
|---|---|---|---|
| Model1 | Baseline training on 192 expert-refined scans | 0.882 ± 0.111 | 8.03 ± 11.27 |
| Model2 | Pre-trained on 4,546 pseudo-labeled scans | 0.889 ± 0.097 | 8.14 ± 10.85 |
| TotalChest (Model3) | Model2 fine-tuned on 192 expert-refined scans | **0.901 ± 0.092** | **6.89 ± 9.42** |

Note: Values are mean ± between-scan SD on the 60-scan combined internal test set, using the 71-label set. Metrics were averaged across evaluable structures within each scan before summarizing across scans. HD95 is expressed in millimeters.

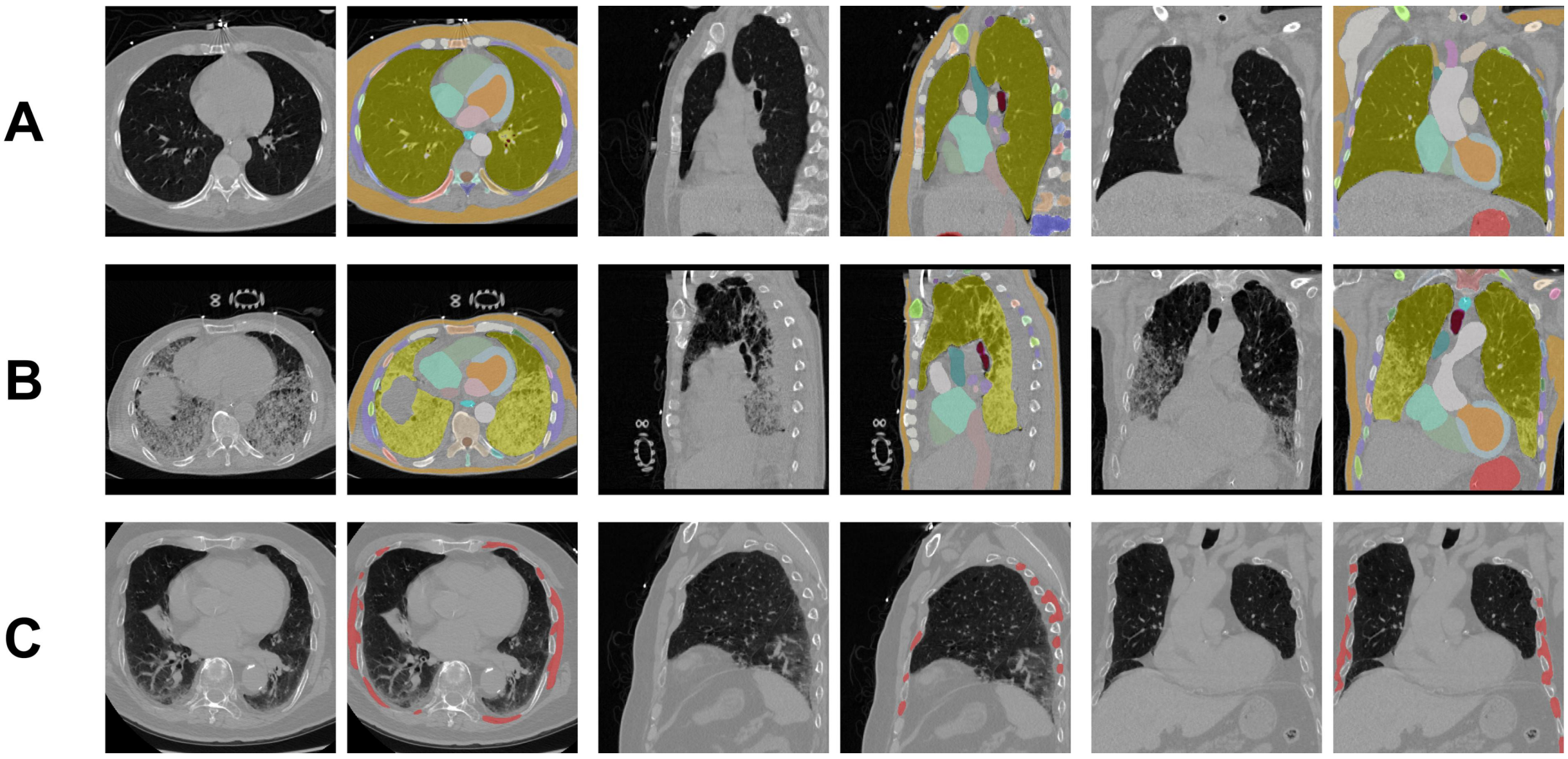

**Figure S1. Representative TotalChest segmentations.**

Rows show a healthy control (A), pneumonia (B), and thoracic deformity (C). Columns show axial CT and segmentation overlay, coronal CT and overlay, and sagittal CT and overlay.

# Supplementary Methods S2. Anatomical attenuation association analysis

Networks were constructed and compared using Python 3.11 and two-sided tests. Table S3 summarizes cohort characteristics; Tables S4–S5 report global and community metrics.

## S2.1 Methods

### Network construction

Each group network comprised 71 anatomical nodes. Mean CT attenuation was measured within each structure’s mask, with both lungs combined into one label. For each structure, a linear model with age and sex was fitted in healthy controls and applied to all groups; observed minus predicted HU values supplied the residuals. Spearman correlations of these residuals across scans defined edge weights. Edges satisfying $|r| > 0.4$ and unadjusted $P < 0.05$ formed an undirected network. The magnitude cutoff was a pragmatic choice between Cohen’s medium (0.3) and large (0.5) correlation benchmarks [R3]. Correlation P values used an asymptotic t approximation. Network construction depends on ranks and is insensitive to rank-preserving intensity transformations.

### Global network metrics

Density was the retained edge count divided by 2,485 possible pairs among 71 nodes. The average clustering coefficient summarized local clustering, and the Louvain algorithm provided modularity and community partitions [R4].

### Node-degree comparison

Node degree was the number of retained edges incident to a structure. For each disease-control comparison, group labels were randomly permuted 1,000 times, networks were reconstructed using the same threshold, and degree differences were recomputed ($\Delta k$ = healthy degree − disease degree). The two-sided empirical P value was calculated as $P = \frac{1 + B}{1000 + 1}$. Here B is the number of permutations whose absolute degree difference is at least as large as the observed absolute degree difference. P values were corrected across 71 nodes using the Benjamini–Hochberg FDR procedure [R5]. Adjusted $P < 0.05$ identified significant degree differences.

### Pairwise correlation comparison

Spearman correlation differences were evaluated across all 2,485 structure pairs, including pairs below the network-entry threshold. Differences were defined as healthy minus disease values. Fisher-transformed correlations were compared using the following approximate statistic, with group 1 denoting healthy controls and group 2 the disease group:

$$Z = \frac{Z_1 - Z_2}{\sqrt{\frac{1}{n_1 - 3} + \frac{1}{n_2 - 3}}}$$

where $Z_1$ and $Z_2$ are the Fisher-transformed correlation coefficients for the two groups, and $n_1$ and $n_2$ are the respective sample sizes. The resulting Z statistic was treated as approximately standard normal under the null hypothesis of no difference. P values were corrected for multiple comparisons across all $71×70/2=2485$ unique organ pairs using the Benjamini-Hochberg method. Pairs with FDR-adjusted $P<.05$ were considered significantly different between groups.

### Community comparison

Community partitions were obtained separately for each group using the Louvain algorithm. Adjusted Rand index (ARI) and normalized mutual information (NMI) summarized similarity between each disease group and healthy controls.

## S2.2 Results

### Global network characteristics

Under the primary threshold, disease groups had numerically higher density, clustering, and modularity than controls (0.345, 0.720, and 0.081, respectively; Table S4). Pneumonia had the highest density (0.366) and modularity (0.149), while ARDS with sepsis had the highest clustering (0.771). Main-text Figure 5 shows the healthy network; Figures S2–S3 show the disease networks.

### Node-degree differences

Permutation tests with FDR correction identified 20, 12, 2, and 20 structures with degree differences in pneumonia, sepsis, ARDS, and ARDS with sepsis, respectively (main-text Table 2). Several cardiovascular structures had higher degree relative to controls.

In pneumonia, higher degrees included the four cardiac chambers, several great vessels, spinal cord, myocardium, pectoralis major, pulmonary artery, and selected ribs. Lower degrees were observed for the lung, right adrenal gland, right brachiocephalic vein, and pulmonary airway.

In sepsis, higher degrees included the four cardiac chambers, pulmonary and caval veins, right common carotid artery, pulmonary artery, costal cartilages, and subcutaneous fat. The right brachiocephalic vein had lower degree. The right adrenal gland had no significant degree difference, although several of its pairwise correlations differed.

In ARDS, significant degree differences were limited to the left atrium and left ventricle. ARDS with sepsis showed lower lung degree and higher degrees for several cardiovascular structures, intercostal muscles, and pectoralis major.

### Pairwise correlation differences

Fisher-based comparisons identified 743, 719, 416, and 876 structure pairs with different correlations in pneumonia, sepsis, ARDS, and ARDS with sepsis, respectively, relative to healthy controls (FDR-adjusted $P < 0.05$).

Main-text Table 3 presents selected pairs. In pneumonia, myocardium–pulmonary artery correlations were 0.30 in controls and 0.70 in disease; right adrenal–pulmonary artery correlations were −0.22 and 0.35. In sepsis, 39 correlations involving the right adrenal gland differed from controls, including its inferior vena cava correlation (0.101 versus 0.319).

## Community partitions

Under the primary threshold, disease groups had numerically higher modularity than controls. ARI values ranged from 0.833 to 0.883 and NMI values from 0.740 to 0.805, showing substantial similarity between disease and control community partitions (Table S5).

**Table S3. Baseline characteristics of the study population.**

| Characteristic | Healthy (n=2230) | Pneumonia (n=455) | Sepsis (n=410) | ARDS (n=189) | ARDS+Sepsis (n=683) |
| --- | --- | --- | --- | --- | --- |
| Age(y), mean ± SD | 47.2 ± 11.8 | 54.7 ± 17.1 | 53.0 ± 14.5 | 57.1 ± 15.5 | 59.2 ± 15.3 |
| Sex, male, n | 1010 | 233 | 189 | 82 | 393 |
| Height (cm), mean ± SD | 166.5 ± 5.9 | 168.0 ± 6.9 | 167.2 ± 7.6 | 167.3 ± 7.6 | 167.0 ± 7.8 |
| Weight (kg), mean ± SD | 65.4 ± 11.6 | 67.4 ± 12.4 | 67.5 ± 12.2 | 67.3 ± 12.2 | 66.1 ± 13.4 |
| Hypertension, n | — | 254 | 243 | 87 | 356 |
| Diabetes, n | — | 88 | 141 | 38 | 189 |
| Chronic heart failure, n | — | 32 | 31 | 9 | 64 |
| Coronary heart disease, n | — | 83 | 67 | 25 | 129 |
| Chronic kidney disease, n | — | 47 | 55 | 11 | 103 |
| Malignant solid tumor, n | — | 63 | 49 | 21 | 77 |
| COPD, n | — | 46 | 47 | 16 | 60 |

Note: Continuous variables are mean ± standard deviation; categorical variables are counts. A dash indicates that comorbidity data were not reported for controls, whose screening criteria excluded known major cardiopulmonary disease, chronic kidney disease, or malignancy. ARDS, acute respiratory distress syndrome; COPD, chronic obstructive pulmonary disease.

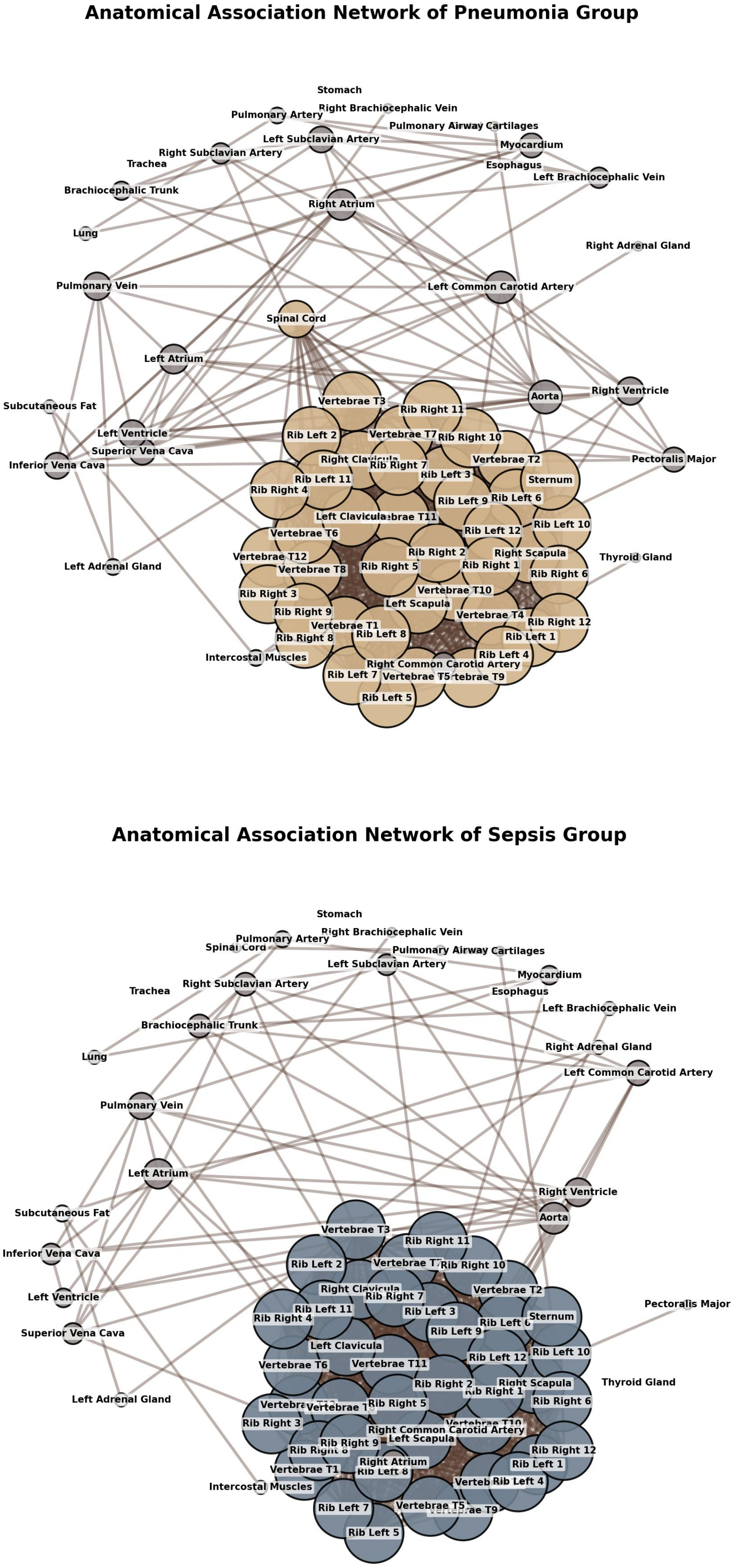

Figure S2. Anatomical attenuation association networks in pneumonia (upper panel) and sepsis (lower panel). Nodes represent 71 structures, with both lungs combined into one node; node size denotes degree. Edges represent Spearman correlations of age- and sex-adjusted CT attenuation satisfying $|r| > 0.4$ and unadjusted $P < 0.05$.

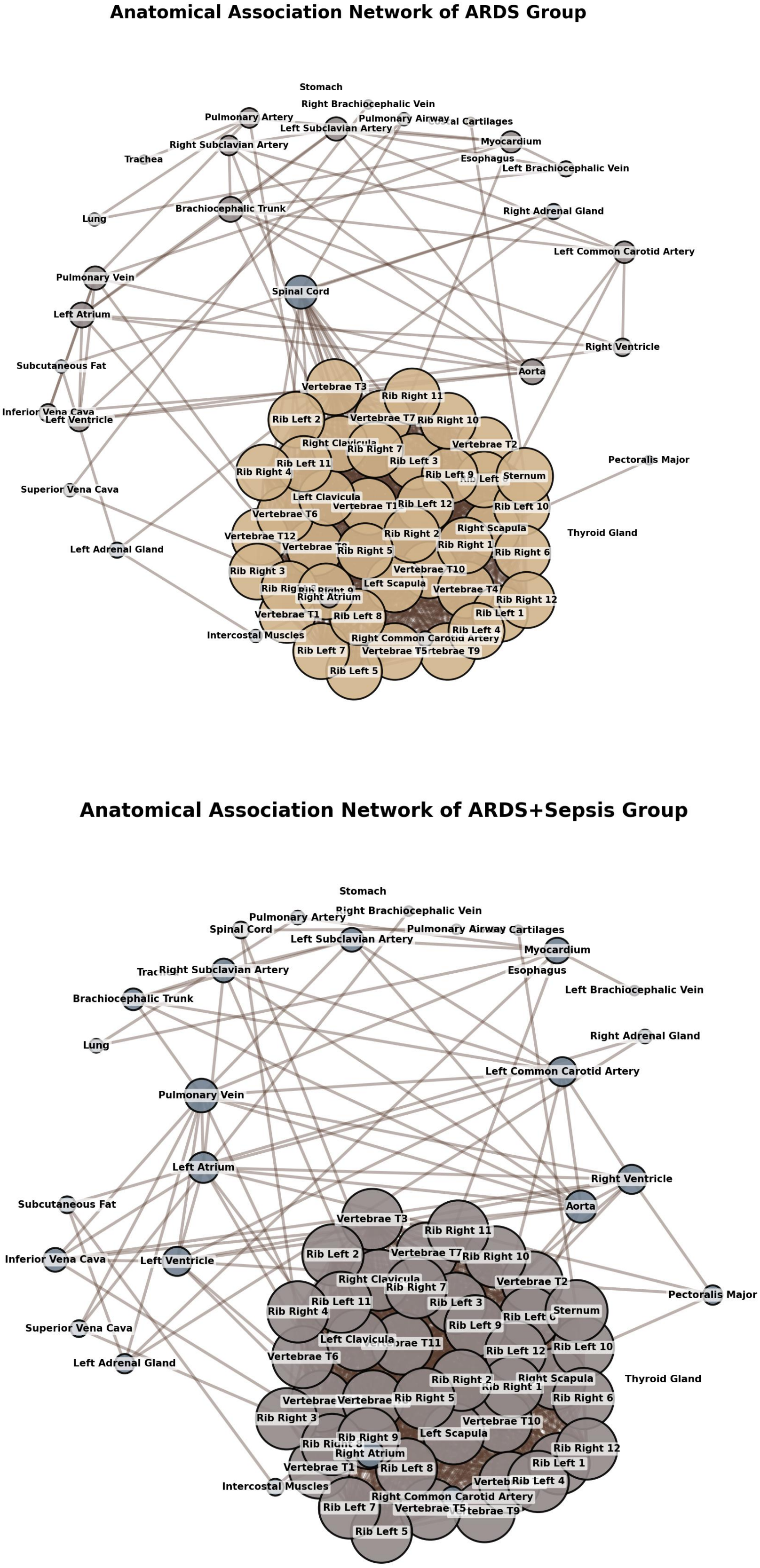

Figure S3. Anatomical attenuation association networks in ARDS (upper panel) and ARDS with sepsis (lower panel). Nodes represent 71 structures, with both lungs combined into one node; node size denotes degree. Edges represent Spearman correlations of age- and sex-adjusted CT attenuation satisfying $|r| > 0.4$ and unadjusted $P < 0.05$.

# Supplementary Methods S3. Sensitivity analyses

Sensitivity analyses evaluated two aspects of the primary network analysis: the edge-selection criterion and adjustment for recorded comorbidities. The same five groups and 71 anatomical nodes were retained. Global metrics, community partitions, and node-degree results were compared with the primary analysis.

## S3.1 Alternative edge-selection criterion

The primary criterion combined $|r| > 0.4$ with unadjusted $P < 0.05$. The alternative criterion retained correlations with FDR-adjusted $P < 0.05$ without a minimum correlation magnitude. Networks were reconstructed under this significance-only criterion, and density, average clustering coefficient, modularity, and community similarity were summarized in Tables S4–S5.

Under significance-only selection, controls had the highest density (0.775 versus 0.505–0.636 in disease groups) and clustering (0.831 versus 0.792–0.809), reversing the primary ordering. Modularity remained numerically higher in disease groups (0.153–0.235) than in controls (0.077; Table S4). Thus, higher disease-group modularity was observed under both criteria, while density and clustering rankings differed between criteria.

Fewer significant node-degree differences were observed under the alternative criterion, including none in sepsis. Relative to healthy controls, ARI values ranged from 0.685 to 0.836 and NMI values from 0.564 to 0.782, compared with 0.833–0.883 and 0.740–0.805 under the primary criterion. Table S5 provides the group-specific values for both network constructions.

## S3.2 Additional comorbidity adjustment

Partial Spearman correlations were adjusted for age, sex, hypertension, diabetes, chronic heart failure, coronary heart disease, chronic kidney disease, malignant solid tumor, and COPD. Networks retained the primary criterion of $|r| > 0.4$ and unadjusted $P < 0.05$. Node-degree patterns were compared with those from the primary age- and sex-adjusted analysis. Degrees were highly correlated between analyses ($r \geq 0.93$, $P < 0.001$; pneumonia $r \geq 0.98$), indicating agreement in degree patterns after adjustment for the additional recorded comorbidities.

**Table S4. Global network metrics under two edge-selection criteria.**

| Group | Edges | Density | Clustering | Modularity |
|---|---|---|---|---|
| Primary threshold | | | | |
| Healthy | 857 | 0.345 | 0.720 | 0.081 |
| Pneumonia | 909 | 0.366 | 0.760 | 0.149 |
| Sepsis | 877 | 0.353 | 0.767 | 0.122 |
| ARDS | 886 | 0.357 | 0.738 | 0.111 |
| ARDS+Sepsis | 888 | 0.357 | 0.771 | 0.136 |
| Significance-only threshold | | | | |
| Healthy | 1927 | 0.775 | 0.831 | 0.077 |
| Pneumonia | 1580 | 0.636 | 0.809 | 0.180 |
| Sepsis | 1524 | 0.613 | 0.808 | 0.153 |
| ARDS | 1254 | 0.505 | 0.792 | 0.235 |
| ARDS+Sepsis | 1486 | 0.598 | 0.800 | 0.195 |

Note: All networks contain 71 nodes. Density equals edge count divided by 2,485, rounded to three decimal places. Clustering is the mean local clustering coefficient. Modularity was calculated using the Louvain algorithm. The primary criterion retains $|r| > 0.4$ and unadjusted $P < 0.05$; the significance-only criterion retains FDR-adjusted $P < 0.05$ without a minimum $|r|$.

**Table S5. Community metrics under two edge-selection criteria.**

| Group | Modularity | ARI (vs. Healthy) | NMI (vs. Healthy) |
|---|---|---|---|
| Primary threshold | | | |
| Healthy | 0.081 | — | — |
| Pneumonia | 0.149 | 0.833 | 0.776 |
| Sepsis | 0.122 | 0.875 | 0.805 |
| ARDS | 0.111 | 0.835 | 0.758 |
| ARDS+Sepsis | 0.136 | 0.883 | 0.740 |
| Significance-only threshold | | | |
| Healthy | 0.077 | — | — |
| Pneumonia | 0.180 | 0.836 | 0.782 |
| Sepsis | 0.153 | 0.685 | 0.564 |
| ARDS | 0.235 | 0.784 | 0.687 |
| ARDS+Sepsis | 0.195 | 0.784 | 0.734 |

Note: ARI and NMI compare each disease-group partition with the healthy-control partition; values nearer 1 indicate greater similarity. Modularity was calculated using the Louvain algorithm. ARI, adjusted Rand index; NMI, normalized mutual information.

# Supplementary Methods S4. Intercostal muscle volume index

## S4.1 Measurement and comparison

Intercostal muscle volume was calculated from TotalChest segmentation masks and expressed in milliliters. ICVI was defined as muscle volume divided by body surface area (BSA), yielding $mL/m^2$. This expresses the segmented volume relative to body size for comparisons across participants. BSA, in square meters, was calculated from height and weight using the Mosteller formula [R2], where h is height in centimeters and w is weight in kilograms:

$$BSA = \sqrt{\frac{h \times w}{3600}}$$

ICVI analysis included the same 3,967 scans as the network analysis: 2,230 healthy controls, 455 pneumonia, 410 sepsis, 189 ARDS, and 683 ARDS with sepsis. The control distribution departed from normality (Shapiro–Wilk $P < 0.001$). Each disease group was compared separately with the same healthy-control group using a two-sided Mann–Whitney U test, without covariate or multiplicity adjustment. Reported medians and interquartile ranges summarize the distributions.

## S4.2 Results

ICVI was lower in all four disease groups than in healthy controls (all unadjusted $P < 0.001$; Table S6). Median ICVI was 257.3 $mL/m^2$ (interquartile range, 220.5–313.3) in controls and 225.0 $mL/m^2$ (196.1–290.3) in sepsis. Main-text Figure 6 displays the individual scan values and group distributions: boxes indicate medians and interquartile ranges, whiskers extend to values within 1.5 times the interquartile range, and the dashed line marks the control median. These comparisons demonstrate lower body-size–indexed intercostal muscle volume across the four disease groups.

**Table S6. ICVI comparisons with healthy controls.**

| Disease group | Disease n | Control n | Mann-Whitney P |
| --- | --- | --- | --- |
| Pneumonia | 455 | 2230 | <0.001 |
| Sepsis | 410 | 2230 | <0.001 |
| ARDS | 189 | 2230 | <0.001 |
| ARDS with sepsis | 683 | 2230 | <0.001 |

Note: P values are from two-sided Mann–Whitney U comparisons with healthy controls and are unadjusted for multiple testing. The same 2,230 controls were used for each comparison; the total cohort comprised 3,967 scans.

# Supplementary Methods S5. Dataset summary

Table S7 summarizes the development, evaluation, and application datasets. The 30 pathological internal scans are part of the 60-scan internal test set. Both quantitative applications used all 3,967 scans in the application cohort.

**Table S7. Datasets and their roles.**

| Dataset | Scans | Role and relation |
| --- | --- | --- |
| Expert-refined development data | 192 | Baseline training and fine-tuning; five-fold baseline procedure. |
| Unlabeled development data | 4,546 | Pseudo-label generation and pre-training. |
| Combined internal test | 60 | 30 pathological + 30 normal; independent of training. |
| Pathological internal subset | 30 | Included within the 60 internal test scans. |
| Public TotalSegmentator benchmark | 200 | Comparison across 60 shared thoracic structures. |
| Public COVID-19 evaluation | 20 | Independent of training; lung segmentation evaluation. |
| Application cohort | 3,967 | Attenuation-network analysis and ICVI group comparisons. |

Note: Internal and COVID-19 evaluation scans were independent of training. The combined internal test set was also used for confidence-threshold selection (Section S1.5).

Model development included 192 annotated scans selected from 244 examinations and 4,546 unlabeled scans selected from 4,675. The application cohort included 3,967 of 5,486 screened examinations after exclusion for age below 18 years (338), incomplete thoracic or intercostal muscle coverage (711), severe artifacts (183), or missing diagnostic information (287). Main-text Figure 1 shows application-cohort selection, and Figure 2 illustrates model training.

## References

[R1] Isensee F, Jaeger PF, Kohl SAA, Petersen J, Maier-Hein KH. nnU-Net: a self-configuring method for deep learning-based biomedical image segmentation. Nat Methods. 2021;18(2):203-211. doi:10.1038/s41592-020-01008-z.

[R2] Mosteller RD. Simplified calculation of body-surface area. N Engl J Med. 1987;317(17):1098. doi:10.1056/NEJM198710223171717.

[R3] Cohen J. A power primer. Psychol Bull. 1992;112(1):155–159. doi:10.1037/0033-2909.112.1.155.

[R4] Blondel VD, Guillaume JL, Lambiotte R, Lefebvre E. Fast unfolding of communities in large networks. J Stat Mech. 2008;2008(10):P10008. doi:10.1088/1742-5468/2008/10/P10008.

[R5] Benjamini Y, Hochberg Y. Controlling the false discovery rate: a practical and powerful approach to multiple testing. J R Stat Soc B. 1995;57(1):289–300. doi:10.1111/j.2517-6161.1995.tb02031.x.